\documentclass[11pt]{article}
\usepackage{acl}
\usepackage{times}
\usepackage{latexsym}
\usepackage[T1]{fontenc}
\usepackage{textcomp}
\usepackage[utf8]{inputenc}
\usepackage{microtype}
\IfFileExists{inconsolata.sty}{\usepackage{inconsolata}}{}
\usepackage{graphicx}
\usepackage{booktabs}
\usepackage{array}
\usepackage{multirow}
\usepackage{amsmath}
\usepackage{xcolor}
\usepackage{colortbl}
\usepackage{tikz}
\usetikzlibrary{arrows.meta,positioning,fit}
\usepackage{listings}
\usepackage{enumerate}

\usepackage{hyperref}
\usepackage{xurl}
\definecolor{artblue}{RGB}{30,75,112}
\definecolor{artteal}{RGB}{20,105,98}
\definecolor{artgray}{RGB}{244,246,248}
\definecolor{artstatusidle}{HTML}{F7F9FB}
\definecolor{artcodeborder}{HTML}{D8DEE5}
\definecolor{artcodekeyword}{HTML}{1F4B7A}
\definecolor{artcodestring}{HTML}{A34F30}
\definecolor{artcodename}{HTML}{267F99}
\definecolor{artcodetext}{HTML}{282D33}
\newcommand{\art}{\textsc{ART}}

\lstdefinestyle{artcontract}{
  basicstyle=\fontsize{8}{10}\selectfont\ttfamily\color{artcodetext},
  keywordstyle=\color{artcodekeyword},stringstyle=\color{artcodestring},
  emph={AgentCoreRuntimeApp,MigrationReward,OpenAIModel,Agent,invoke,prepare_task},
  emphstyle=\color{artcodename},
  backgroundcolor=\color{white},numbers=none,
  frame=tb,framerule=0.35pt,rulecolor=\color{artcodeborder},
  framesep=5pt,xleftmargin=5pt,xrightmargin=5pt,
  breaklines=false,upquote=true,captionpos=b,
  aboveskip=6pt,belowskip=0pt,
  abovecaptionskip=9pt,belowcaptionskip=0pt}
\title{AgentCore RL Toolkit: Scalable and Portable \\
Reinforcement Learning for Long-Horizon LLM Agents}
\author{
  \textbf{Yuzhe Lu, Like Hui, Youzhi Luo, Linbo Liu, Siheng Xiong}, \\
  \textbf{Yawei Wang, Qing Ping, Danylo Vashchilenko, Panpan Xu, Jun Huan} \\
  AWS AgentCore \\
  {\small\texttt{\{yuzhelu,likehui,yzluo,linbol,sihengx\}@amazon.com}} \\
  {\small\texttt{\{yawenwan,pingqing,vdanylo,xupanpan,lukehuan\}@amazon.com}}
}
\begin{document}
\maketitle

\begin{abstract}
Long-horizon large language model (LLM) agents need environments that preserve state during long I/O waits and provide strong isolation to prevent their actions from affecting other workloads. Amazon Bedrock AgentCore Runtime meets these needs through isolated, serverless microVM sessions, while scaling CPU to zero during I/O-only waits and reclaiming idle memory. To enable model customization for agents running on this execution foundation, we present AgentCore RL Toolkit (ART), an open-source toolkit for scalable and portable agentic reinforcement learning (RL). ART's server and rollout SDK coordinate long-running agent executions, while a shared rollout gateway captures token-level training trajectories and connects the same agent to different training frameworks and APIs. Users can therefore train existing agents on their chosen infrastructure while retaining their prompts, tools, and control flow. Across six industry and research applications, including code migration, automotive assistance, and biomedical evidence retrieval, RL training with ART yields relative performance gains of 11.6\%--78.8\%.
\end{abstract}

\noindent\textbf{Code:} \href{https://github.com/awslabs/agentcore-rl-toolkit}{\nolinkurl{awslabs/agentcore-rl-toolkit}}

\noindent\textbf{Demo video:} \href{https://youtu.be/tvY_YnMwfb0}{\nolinkurl{youtu.be/tvY_YnMwfb0}}

\begin{figure*}[t]
\centering
\includegraphics[width=0.9\textwidth]{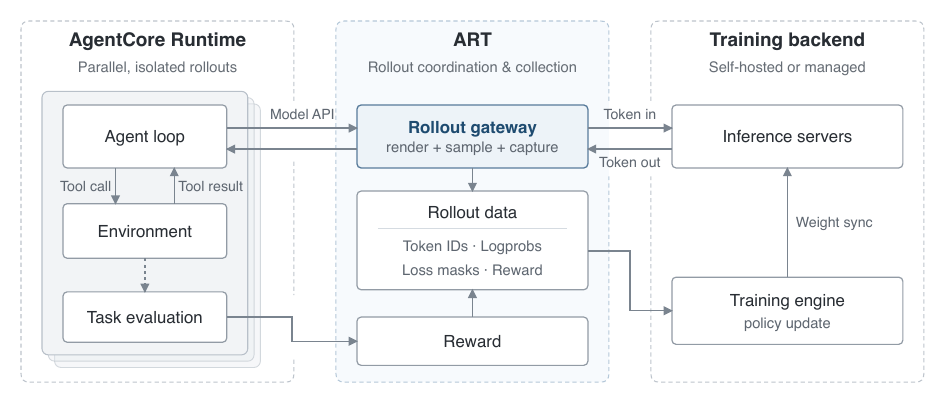}
\vspace{-3mm}
\caption{\textbf{\art's training workflow.} Agents interact with their environments on Runtime and call the model through a shared rollout gateway. The gateway sends prompt token IDs to the inference servers and receives generated token IDs with log probabilities. Captured token histories and task rewards form training data for policy updates. ART can run alongside the backend or on a separate client host. The same agent implementation supports verl, slime, SkyRL, Tinker, and SageMaker training session APIs through backend integrations.}
\label{fig:architecture}
\vspace{-3mm}

\end{figure*}

\section{Introduction}
LLM agents carry out tasks through multiple model calls, tool execution, and interactions with external services. Their execution combines local computation with potentially long waits for responses. While waiting, the execution environment may still need to preserve files, processes, and other task state. Agents may also execute untrusted code, requiring strong isolation to prevent one session from accessing or modifying another session's state. These workloads therefore call for a compute primitive that preserves execution state, enforces isolation, and adapts to changing resource demands.

Amazon Bedrock AgentCore Runtime offers such a primitive. Its serverless microVM compute provides isolated sessions that retain execution state for up to eight hours \citep{art_runtime_sessions}. It improves resource and cost efficiency by scaling CPU to zero during I/O-only waits and reclaiming idle memory \citep{art_runtime_pricing}.

We build on this foundation with AgentCore RL Toolkit (\art), an open-source toolkit (Apache-2.0) that enables researchers and practitioners to customize agent models through RL on AgentCore Runtime. Users can train an existing agent by following a simple rollout contract and providing a reward function, while retaining its prompts, tools, and control flow from deployment. Because RL draws repeated samples across tasks, training involves coordinating many concurrent rollouts of varying duration and collecting their model interactions and task outcomes. As users differ in their access to GPU resources, \art\ supports training on dedicated GPU clusters or on-demand GPU instances, and through managed training APIs.

To address these requirements, \art\ is designed for both scalability and portability in agentic RL training. For \textbf{scalability}, \art's server and rollout SDK manage background execution and result collection for thousands of rollouts, while enforcing shared limits on launch rate and concurrency. For \textbf{portability}, a shared rollout gateway serves standard model APIs and captures token-level training data, which backend integrations adapt for verl \citep{sheng2025hybridflow}, slime \citep{slime_github}, SkyRL \citep{griggs2025skrylv01}, Tinker \citep{thinkingmachines2026tinker}, and SageMaker training session APIs \citep{art_sagemaker_training_sessions}. This separation allows users to choose their training backend while keeping agent implementations unchanged.

We evaluate \art\ across six industry and research applications. Our terminal-use agent training spans 12,000+ distinct environments, with over 1,000 running concurrently per training step. Training the same biomedical agents with verl and SageMaker demonstrates backend portability.

\section{System Design}
\label{sec:design}
Training long-horizon agents requires coordinating concurrent rollouts that may run for hours. Since training resources vary across users, the same agent should also work across different training frameworks and APIs. \art\ addresses these requirements through composable components (Figure~\ref{fig:architecture}). Its server and rollout SDK manage agent execution and result collection on AgentCore Runtime, while a shared gateway connects the agent's model API to backend sampling and training interfaces. This separation lets users combine the components or adopt them individually to fit their training setup.

\begin{lstlisting}[
  style=artcontract,float=!t,
  caption={\textbf{Serving a Strands coding agent on AgentCore Runtime with ART.} Tool setup, task preparation, and reward implementation are omitted.},
  label={lst:agent-contract}
]
from agentcore_rl_toolkit import AgentCoreRuntimeApp
from strands import Agent
from strands.models.openai import OpenAIModel

app = AgentCoreRuntimeApp()

@app.entrypoint
def invoke(payload):
    cfg = payload["_config"]
    repo_dir, prompt = prepare_task(payload)

    model = OpenAIModel(
        client_args={"base_url": cfg["base_url"],
                     "api_key": cfg["api_key"]},
        model_id=cfg["model_id"])
    agent = Agent(
        model=model, tools=[shell, editor])
    agent(prompt)

    reward = reward_fn(repo_dir)
    return {"reward": reward}

app.run()
\end{lstlisting}

\subsection{Agent Serving and Rollout Contract}
\label{sec:contract}
To host an agent for rollout execution on AgentCore Runtime, users provide an HTTP server with \texttt{/invocations} as the execution entrypoint and \texttt{/ping} for health reporting. Within the entrypoint, users can implement any agent using the framework of their choice. To let the agent use the model being trained, \art\ additionally passes inference configuration in each task payload. \art\ further requires the entrypoint to return a scalar \texttt{reward} as the learning signal. Example~\ref{lst:agent-contract} illustrates this contract with a Strands\footnote{\url{https://strandsagents.com/}} coding agent.

\art\ implements the HTTP serving contract through \texttt{AgentCoreRuntimeApp}, where users register their agent function with the \texttt{@app.entrypoint} decorator. As rollouts vary in duration and may run for hours, holding a single HTTP request open until completion risks timeouts and disconnections. The server therefore supports running the entrypoint as a background task and immediately returning an invocation ID once the invocation is accepted. While the task runs, the app reports busy through \texttt{/ping} to prevent idle termination, allowing execution to continue for up to Runtime's eight-hour session lifetime \citep{art_runtime_sessions}. After execution finishes, the server stores the result for subsequent retrieval.

\subsection{Rollout Invocation and Coordination}
\label{sec:execution}
\begin{figure}[ht]
\centering
\begin{tikzpicture}[
  x=1cm,y=-1cm,
  font=\sffamily\fontsize{8.5}{10}\selectfont,
  seqrequest/.style={-{Stealth[length=1.4mm,width=1mm]},line width=.55pt},
  seqreply/.style={seqrequest,dashed},
  seqlife/.style={draw=black!35,densely dashed,line width=.4pt}
]
\path[use as bounding box] (0,-.18) rectangle (7.7,5.85);

\node[anchor=base] at (.75,.32) {\textbf{Rollout SDK}};
\node[anchor=base] at (2.9,.32) {\textbf{Runtime app}};
\node[anchor=base] at (5.05,.32) {\textbf{Agent task}};
\node[anchor=base] at (6.95,.32) {\textbf{App status}};

\draw[seqlife] (.75,.65)--(.75,5.8);
\draw[seqlife] (2.9,.65)--(2.9,5.8);
\draw[seqlife] (5.05,.65)--(5.05,5.8);

\fill[artstatusidle] (6.35,.65) rectangle (7.55,1.6);
\fill[artblue!10] (6.35,1.6) rectangle (7.55,4.25);
\fill[artstatusidle] (6.35,4.25) rectangle (7.55,5.8);
\draw[draw=black!30,line width=.4pt]
  (6.35,.65) rectangle (7.55,5.8);
\draw[draw=black!30,line width=.4pt] (6.35,1.6)--(7.55,1.6);
\draw[draw=black!30,line width=.4pt] (6.35,4.25)--(7.55,4.25);
\node[text=black!65] at (6.95,1.125) {Idle};
\node[text=artblue] at (6.95,2.925) {Busy};
\node[text=black!65] at (6.95,5.025) {Idle};

\draw[draw=artblue,fill=artblue!15,line width=.5pt]
  (4.96,1.6) rectangle (5.14,4.25);
\draw[seqrequest] (.75,1)--(2.9,1)
  node[midway,above=2pt] {Start rollout};
\draw[seqrequest] (2.9,1.6)--(4.96,1.6)
  node[midway,above=2pt] {Run agent};
\draw[seqreply] (2.9,2.2)--(.75,2.2)
  node[midway,above=2pt] {Accepted};
\node[align=center,text=black!65]
  at (3.975,3) {Agent loop};

\draw[seqrequest] (.75,2.8)--(2.9,2.8)
  node[midway,above=2pt] {Poll};
\draw[seqreply] (2.9,3.4)--(.75,3.4)
  node[midway,above=2pt] {Running};
\node[text=black!65] at (1.825,3.85) {$\vdots$};

\draw[seqreply] (4.96,4.25)--(2.9,4.25)
  node[midway,above=2pt] {Finished};
\draw[seqrequest] (.75,4.85)--(2.9,4.85)
  node[midway,above=2pt] {Poll};
\draw[seqreply] (2.9,5.45)--(.75,5.45)
  node[midway,above=2pt] {Result};
\end{tikzpicture}
\vspace{-4mm}
\caption{\textbf{Background rollout execution and polling.} Polling retrieves status and results while the agent loop runs independently. App status shows the application's health signal to Runtime.}
\label{fig:http-rollout}
\vspace{-5mm}
\end{figure}
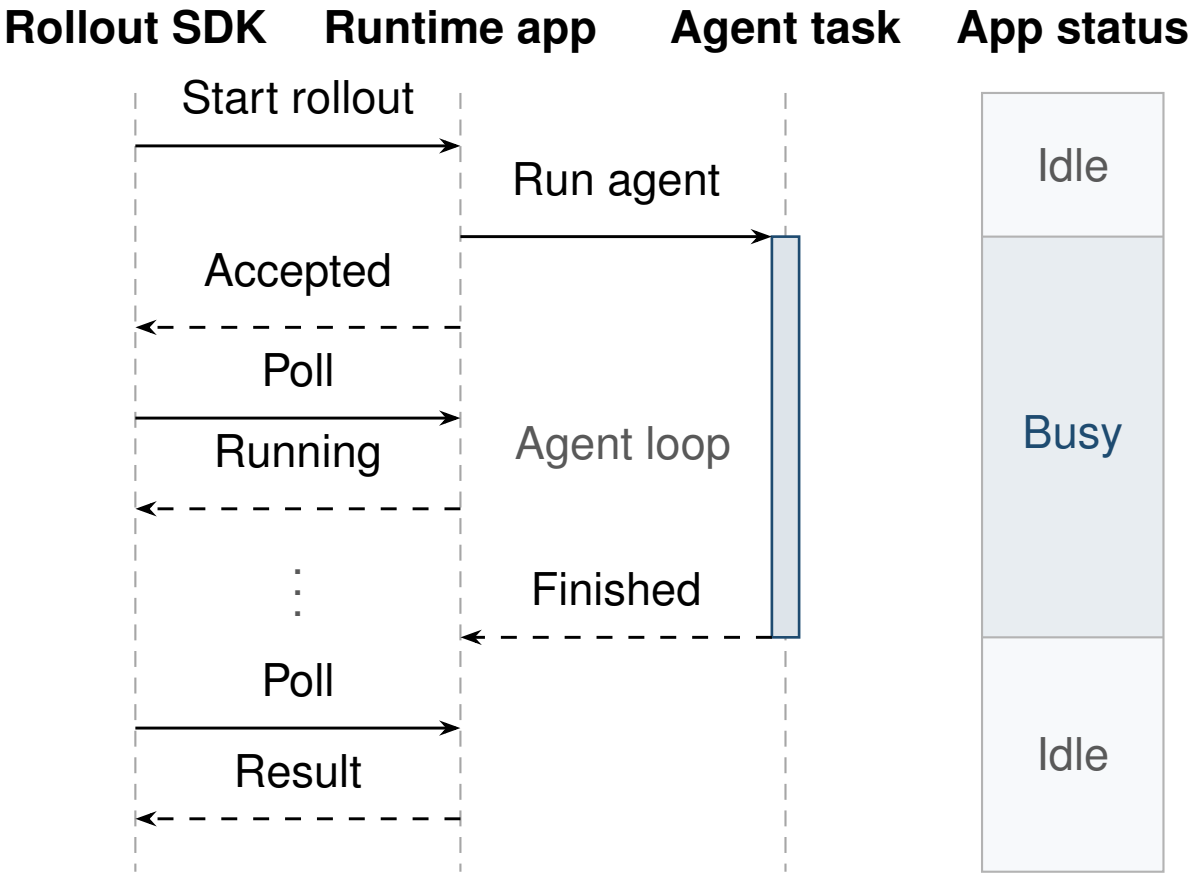

Once a rollout has been submitted for background execution, the training process still needs to wait for completion and collect its result. The rollout SDK provides an invocation handle for this purpose, allowing training code to await the result without implementing polling:
\begin{lstlisting}[style=artcontract,frame=none,
  xleftmargin=0pt,xrightmargin=0pt,belowskip=6pt]
handle = await client.invoke(
    task, session_id=sid, background=True)
result = await handle.result()
\end{lstlisting}
Internally, \texttt{handle.result()} polls the application using its session and invocation IDs until it receives the result (Figure~\ref{fig:http-rollout}). For long-running rollouts, the delay in detecting completion is small relative to execution time. Alternatively, completion notifications could be delivered through callbacks, but this would require an extra receiving endpoint.

Beyond collecting individual results, training also requires coordinating many concurrent rollouts. Launching a batch can generate a burst of session-creation requests, which \art\ paces with a rate limiter. Since running rollouts can accumulate even at a controlled launch rate, a semaphore also bounds the number of concurrent rollouts. Finally, when submissions originate from multiple independent worker processes, applying the full budget separately in each process can exceed the intended limits. To enforce these limits across workers, \art\ supports shared rate-limiter and semaphore state through Ray actors.

\subsection{Agent and Environment Placement}
\label{sec:placement}
\begin{figure}[!ht]
\centering
\includegraphics[width=\columnwidth]{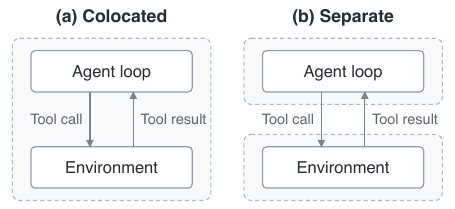}
\caption{\textbf{Agent and environment placement.} Dashed boxes denote isolated Runtime sessions.}
\label{fig:placement}
\vspace{-3mm}
\end{figure}

The rollout contract and execution mechanism described above support both colocated and separate agent--environment placements (Figure~\ref{fig:placement}). Tools may run locally alongside the agent or remotely, for example through an MCP server or a sandbox running in another Runtime session. In both cases, the training process invokes the agent and collects its result through the same interface.

Our office automation agent uses colocated execution to edit documents with applications installed in the same container. When tasks require different software environments, however, separating the agent harness from the sandbox allows the same harness to work across task-specific images. To host these task environments as custom sandboxes on Runtime, \art\ adds a minimal Go binary to each task image. The binary implements the required HTTP contract without adding package dependencies. For example, our terminal agent uses this approach with over 12,000 distinct, task-specific sandbox environments from TMax \citep{art_tmax}. This separation also keeps evaluation under the harness's control. To hide graders during task execution, the harness delivers them to the sandbox only after the agent loop finishes.

\subsection{Multi-Backend Training}
\label{sec:backends}
In addition to running the agent loop, RL requires infrastructure for model sampling and updates. Since access to training compute varies widely across users, \art\ supports multiple training backends. Users with GPU clusters can train through \art's verl \citep{sheng2025hybridflow} or slime \citep{slime_github} integrations. Those using on-demand GPUs can host SkyRL's Tinker-compatible service \citep{griggs2026skyrl_tinker}, while users without GPU infrastructure can use managed Tinker or SageMaker training session APIs \citep{art_sagemaker_training_sessions}. In the API-based setups, the training driver and gateway run on a CPU host, and the service performs sampling and model updates.

Across these setups, the agent uses the same rollout contract and model API. Users can therefore switch training infrastructure via configuration changes while keeping the agent unchanged.

\subsubsection*{Backend-agnostic rollout gateway}
This portability is enabled by a shared rollout gateway that separates the agent's model API from backend-specific sampling and training interfaces.

\begin{figure}[t]
\centering
\includegraphics[width=\columnwidth]{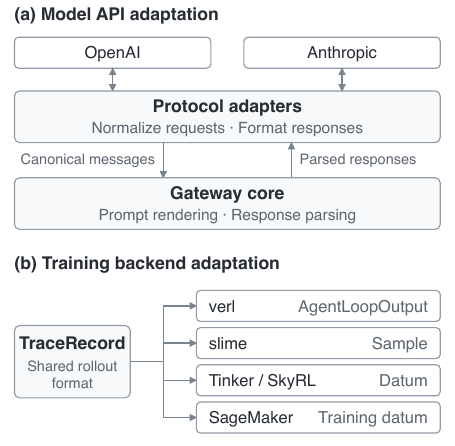}
\caption{\textbf{Gateway adaptation interfaces.} (a) Protocol adapters normalize messages and tool schemas for model-specific rendering and parsing. (b) The common \texttt{TraceRecord} format is converted into each backend's native training input. Tinker and SkyRL share an integration; SageMaker denotes the training session APIs.}
\label{fig:gateway-interfaces}
\vspace{-3mm}
\end{figure}

\textbf{Model API adaptation.} On the agent side, protocol adapters normalize OpenAI- and Anthropic-compatible requests into canonical messages and tool schemas. A model-specific renderer then applies the chat template and tokenizes the prompt for sampling. The generated tokens are parsed into text, reasoning, and tool calls, which the adapter returns in the agent's API format. This separation lets the model's chat template vary independently of the API protocol (Figure~\ref{fig:gateway-interfaces}(a)).

\textbf{Training backend adaptation.} Alongside the API response, the gateway captures each turn's prompt and generated token IDs, together with log probs for the generated tokens. At rollout completion, it combines this history with the reward and a loss mask in a shared \texttt{TraceRecord} format. Tool outputs remain in the context but are masked from the loss. Backend converters map these records to native training inputs, as shown in Figure~\ref{fig:gateway-interfaces}(b).

\begin{table*}[t]
\centering
\small
\setlength{\tabcolsep}{3.6pt}
\renewcommand{\arraystretch}{1.12}
\begin{tabular}{@{}
  >{\raggedright\arraybackslash}m{2.3cm}
  >{\raggedright\arraybackslash}m{2.75cm}
  >{\raggedright\arraybackslash}m{2.8cm}
  >{\raggedright\arraybackslash}m{1.75cm}
  >{\raggedright\arraybackslash}m{1.8cm}
  >{\centering\arraybackslash}m{0.9cm}
  >{\centering\arraybackslash}m{0.9cm}
  >{\centering\arraybackslash}m{0.9cm}@{}}
\toprule
Use case & Evaluation set & Model & Trainer & Metric & Initial & SFT & RL \\
\midrule
\multirow[c]{3}{=}{\raggedright Code migration} & \multirow[c]{3}{=}{\raggedright MigrationBench\newline{\footnotesize\citep{liu2026migrationbench}}} & Qwen3.8-27B & verl & \multirow[c]{3}{=}{\raggedright Task success} & 52.0 & -- & 93.0 \\
 & & Qwen3-Coder- & \multirow[c]{2}{=}{\raggedright rLLM} & & \multirow[c]{2}{=}{\centering 43.0} & \multirow[c]{2}{=}{\centering --} & \multirow[c]{2}{=}{\centering 76.0} \\
 & & 30B-A3B & & & & & \\
\arrayrulecolor{black!20}\specialrule{0.3pt}{4pt}{4pt}\arrayrulecolor{black}
Automotive assistance & CAR-bench\newline{\footnotesize\citep{kirmayr-etal-2026-car}} & Qwen3-30B-A3B-\newline Thinking-2507 & verl & Task success & 47.9 & 75.0 & 83.7 \\
\arrayrulecolor{black!20}\specialrule{0.3pt}{4pt}{4pt}\arrayrulecolor{black}
\multirow[c]{4}{=}{\raggedright Biomedical evidence retrieval} & \multirow[c]{4}{=}{\raggedright Biomni Eval1\textsuperscript{*}\newline{\footnotesize\citep{huang2025biomni}}} & \multirow[c]{4}{=}{\raggedright Qwen3.6-27B} & \multirow[c]{2}{=}{\raggedright verl} & \multirow[c]{4}{=}{\raggedright Answer accuracy} & \multirow[c]{2}{=}{\centering 47.8} & \multirow[c]{2}{=}{\centering --} & \multirow[c]{2}{=}{\centering 73.2} \\
 & & & & & & & \\
 & & & \multirow[c]{2}{=}{\raggedright SageMaker} & & \multirow[c]{2}{=}{\centering 45.8} & \multirow[c]{2}{=}{\centering --} & \multirow[c]{2}{=}{\centering 75.0} \\
 & & & & & & & \\
\arrayrulecolor{black!55}\specialrule{0.45pt}{5pt}{5pt}\arrayrulecolor{black}
Office automation & OfficeBench\newline{\footnotesize\citep{wang2024officebench}} & Qwen3-30B-A3B-\newline Instruct & verl & Task success & 24.0 & -- & 41.0 \\
\arrayrulecolor{black!20}\specialrule{0.3pt}{4pt}{4pt}\arrayrulecolor{black}
\multirow[c]{4}{=}{\raggedright Code retrieval} & SWE-Explore & \multirow[c]{4}{=}{\raggedright Qwen3.5-9B} & \multirow[c]{4}{=}{\raggedright SkyRL} & \multirow[c]{4}{=}{\raggedright Line F1} & \multirow[c]{2}{=}{\centering 17.5} & \multirow[c]{2}{=}{\centering --} & \multirow[c]{2}{=}{\centering 30.5} \\
 & {\footnotesize\citep{zhang2026sweexplore}} & & & & & & \\
 & ContextBench Lite & & & & \multirow[c]{2}{=}{\centering 28.0} & \multirow[c]{2}{=}{\centering --} & \multirow[c]{2}{=}{\centering 36.0} \\
 & {\footnotesize\citep{li2026contextbenchbenchmarkcontextretrieval}} & & & & & & \\
\arrayrulecolor{black!20}\specialrule{0.3pt}{4pt}{4pt}\arrayrulecolor{black}
Terminal use & TBLite\newline{\footnotesize\citep{OpenThoughts-TBLite}} & Qwen3.5-9B & verl & Task reward & 44.9 & -- & 65.1 \\
\bottomrule
\end{tabular}
\caption{\textbf{Model customization results on industry use cases (top) and research use cases (bottom).} Trainer is the backend of the reported run; SkyRL is accessed through its Tinker-compatible API, and SageMaker denotes the training session APIs. Scores are on a 0--100 scale. \textsuperscript{*}Audited, disambiguated subset of 138 questions.}
\label{tab:results}
\vspace{-3mm}

\end{table*}

\textbf{Token history preservation.}
RL updates depend on the tokens actually sampled and the contexts under which their probabilities were computed. Reconstructing tokens from response text can change this sequence \citep{agentlightning2025retokenization}. Following the token-in, token-out (TITO) approach described by Hugging Face and Miles \citep{gallouedec2026tito,li2026tito}, the gateway therefore retains prompt and generated token IDs directly.

Assembling consecutive turns into one training sequence also requires each new prompt to extend the previous token history. However, agents resend history as messages, and reserializing a tool call can alter tokenization through changes in argument order or whitespace. With \emph{post-hoc token sequence merging}, the gateway tokenizes each request in full and merges recorded turns whose token prefixes match; mismatches produce separate training rows with repeated context. To avoid these splits, \emph{token history extension}, the default, matches normalized messages against the recorded conversation and reuses the corresponding tokens. The gateway then tokenizes only new content and extends the history before sampling. If earlier messages change, it creates a new branch. Backend integrations share this mechanism through the gateway; Section~\ref{sec:efficiency} evaluates its training-efficiency benefit in a controlled MigrationBench experiment.

\section{Evaluation and Applications}
\label{sec:eval}
We evaluate \art\ on six agentic applications, three from industry (Section~\ref{sec:industry}) and three from research (Section~\ref{sec:research}). For each, we train an open-weight model with RL and compare benchmark performance before and after training (Table~\ref{tab:results}). We also analyze how RL changes agent behavior (Appendix~\ref{sec:appdetails}). Section~\ref{sec:efficiency} then evaluates the efficiency gains from token history extension and explores rollout scheduling.

\subsection{Industry Use Cases}
\label{sec:industry}
\paragraph{Code migration.}
\label{sec:migration}
AWS Transform uses agentic AI for enterprise code modernization, including Java version upgrades,\footnote{\url{https://aws.amazon.com/transform/}} and its researcher team released MigrationBench, a benchmark for migrating Java repositories while preserving build and test behavior \citep{liu2026migrationbench}. On the 300-repository validation set, training Qwen3.8-27B through \art's verl integration raises task success from 52\% to 93\%. With \art's server and rollout SDK, we also train Qwen3-Coder-30B-A3B directly in rLLM \citep{rllm2025}, improving task success from 43\% to 76\% \citep{rllm2026agentcore}. After RL, both models verify success criteria more thoroughly and make more targeted compatibility edits (Appendix~\ref{sec:appdetails}).

\textbf{Automotive assistance.} CAR-bench, from BMW and Augsburg University researchers, tests whether in-car assistants execute vehicle functions, clarify ambiguous requests, and recognize unavailable capabilities \citep{kirmayr-etal-2026-car}. In a joint blog with BMW researchers, we synthesize verifiable training tasks from the environment and perform SFT followed by RL with \art\ \citep{art_synthesis}. Averaged across all tasks in CAR-bench's three splits, task success improves from 47.9\% to 75.0\% after SFT and 83.7\% after RL. The largest gain from RL occurs on the hallucination split, where success increases from 72.0\% to 90.0\%.

\textbf{Biomedical evidence retrieval.} Phylo, which grew out of the open-source Biomni project, uses agents in its Target Atlas application to assemble evidence from multiple sources for drug-target prioritization.\footnote{\url{https://phylo.bio/blog/target-atlas-mjff}} To study this kind of retrieval, we adapt Biomni Eval1 tasks \citep{huang2025biomni} for candidate-gene selection and variant prioritization. We train two Qwen3.6-27B Strands agents, one querying Open Targets with GraphQL and the other querying the GWAS Catalog with DuckDB SQL. Our joint blog post with Phylo shows that training with \art\ and verl improves accuracy from 47.8\% to 73.2\% on 138 questions \citep{art_biomedical}.
To evaluate portability, we train the same agents via SageMaker training session APIs with prompts, tools, and rewards unchanged (Table~\ref{tab:results}).

\subsection{Research Use Cases}
\label{sec:research}
\textbf{Office automation.} OfficeBench \citep{wang2024officebench} requires agents to coordinate calendar, email, spreadsheet, document, PDF, and OCR tools. Tasks can involve extracting data from a PDF, populating a spreadsheet, and emailing the result, with success determined by the resulting file state. On these tasks, \art\ raises the task success of a Strands agent based on Qwen3-30B-A3B-Instruct-2507 from 24\% to 41\% \citep{art_multistep}.

\textbf{Code retrieval.} The SWE-Grep agent retrieves relevant code regions using grep, glob, and read tools. We train Qwen3.5-9B for 30 steps on retrieval tasks derived from real GitHub issues, using \art's SkyRL integration via its Tinker-compatible API \citep{griggs2026skyrl_tinker,art_swegrep}. Line F1 rises from 17.5 to 30.5 on SWE-Explore \citep{zhang2026sweexplore} and from 28.0 to 36.0 on ContextBench Lite \citep{li2026contextbenchbenchmarkcontextretrieval}.

\textbf{Terminal use.} We train Qwen3.5-9B with mini-swe-agent on TMax training data \citep{art_tmax}, running the harness and each task environment in separate Runtime sessions. Task reward on TBLite \citep{OpenThoughts-TBLite} rises from 0.449 to 0.651. Training deploys more than 12,000 distinct sandbox environments, with over 1,000 running concurrently per step.

\begin{figure}[t]
\centering
\includegraphics[width=\columnwidth]{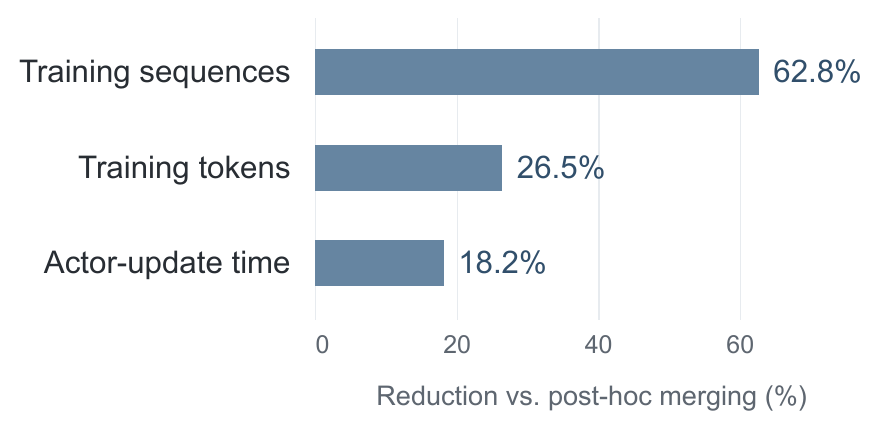}
\caption{\textbf{Token history extension vs.\ post-hoc token sequence merging on MigrationBench}, using Qwen3-Coder-30B-A3B with verl.}
\label{fig:history-efficiency}
\vspace{-5mm}
\end{figure}

\subsection{System Efficiency}
\label{sec:efficiency}
Beyond task performance, we evaluate the training-efficiency gains from token history extension and explore how rollout scheduling can improve inference utilization.

\textbf{Token history extension.} We compare token history extension with post-hoc token sequence merging (Section~\ref{sec:backends}) on MigrationBench, training Qwen3-Coder-30B-A3B through \art's verl integration with identical settings except history handling \citep{art_linear}. Token history extension reduces training sequences by 62.8\% and tokens by 26.5\%, and cuts actor-update time from 29.6 to 24.2 hours, an 18.2\% reduction (Figure~\ref{fig:history-efficiency}).

\textbf{Rollout scheduling.} During rollout execution, inference capacity can also be underutilized when environment preparation occupies slots without making model calls. We explore this issue in SWE-Gym by preparing environments first and holding them in a warm pool before acquiring inference slots. Compared with acquiring slots before setup, this raises average inference concurrency from 116 to 220 of 256 slots and inference requests per minute by $1.20\times$ \citep{art_swegym}.

\section{Related Systems}
Training systems such as verl \citep{sheng2025hybridflow} and slime \citep{slime_github} organize distributed model computation and optimization; \art\ connects agent execution to them through their existing extension points. Similar to ART, rLLM also supports multiple training backends, with a model gateway for trajectory capture \citep{rllm2025}. Its AgentCore integration uses \art's server and rollout SDK for agent execution and coordination. We contributed the initial model gateway to rLLM and collaborated with its team on Java migration training \citep{rllm2026agentcore}. This experience informed \art's design of reusable rollout and gateway components across training frameworks.

Miles's session server captures agent--model interactions and assembles training trajectories following the TITO principle, also described by Hugging Face \citep{li2026tito,gallouedec2026tito}. When a framework already provides trajectory capture, users can retain that implementation and adopt \art's server and rollout SDK through the framework's rollout extension points. This composability also extends to fully managed training services. Amazon SageMaker AI's multi-turn RL service orchestrates training around a user-provided agent on AgentCore Runtime \citep{art_sagemaker_mtrl}. In this setting, users can adopt \art's server SDK alone to execute long rollouts in the background, while SageMaker's SDK reports rewards. For users experimenting across training backends, \art\ still provides a shared gateway so that the same agent implementation and trace-capture logic can be used across integrations.

\section{Conclusion}
We presented \art, a composable toolkit for customizing agent models through RL on AgentCore Runtime. Users can train the same agent across training frameworks and APIs. Across six industry and research applications, RL training with \art\ yields relative performance improvements of 11.6\%--78.8\%. The terminal-use workload demonstrates running 1,000+ concurrent environments, while training the same biomedical agents with verl and SageMaker validates backend portability.

\section*{Acknowledgements}
We used Claude and OpenAI models through Amazon Bedrock for \art\ codebase development, manuscript preparation, and demo production.

\bibliography{custom}

\appendix

\section{Application Details}
\label{sec:appdetails}
\paragraph{Code migration.}
Across both models, analysis of validation repositories that change from failure to success reveals three recurring improvements: verifying the full success criteria, diagnosing the component responsible for an error, and making targeted compatibility edits. For example, on the jReddit repository, the original 30B model takes 91 agent steps, discards useful changes, and declares success while tests still fail. After training with rLLM, the model updates JAXB and Mockito dependencies, adjusts affected imports, and verifies Java 17 bytecode and all 44 tests in 34 steps \citep{rllm2026agentcore}.

\paragraph{Biomedical evidence retrieval.}
We clarify ambiguous source questions while retaining their reference answers, hold database releases fixed, and use a binary reward for matching the reference answer. Of the 25.4 percentage points gained, 17.4 came from correctly answering questions on which the original agents had reached a context or turn limit, and 8.0 came from better answer selection on tasks they already completed \citep{art_biomedical}. Comparing retrieval traces before and after RL shows that the GWAS agent gathers additional study evidence before selecting a gene, while the Open Targets agent issues more focused queries. In the MCP integration evaluation, a Codex agent with GPT Astra answers the same questions, twice per configuration. With the trained agents as tools, it reaches 73.9\% accuracy, compared with 71.7\% using raw database tools, while using 74.8\% fewer Astra tokens. The specialized agents handle queries and intermediate results, so the main agent works with compact answers and supporting evidence.

\paragraph{Code retrieval.}
SWE-Explore and ContextBench Lite contain 848 and 500 tasks, respectively. On ContextBench Lite, we score the agent's final retrieved code regions against the published gold context. All evaluated models use the same prompt, retrieval harness, and scorer, with one attempt per task. The training data contains 1,098 tasks across 18 languages and shares no repositories or commits with the evaluation sets \citep{art_swegrep}.

\paragraph{Rollout scheduling setup.}
The OpenHands SWE-Gym experiment uses rollout batches of 512, with capacity for 512 task containers but only 256 concurrent inference trajectories. This leaves room for a warm pool of up to 256 prepared environments. The baseline acquires an inference slot before environment setup, whereas the alternative acquires it only after setup completes \citep{art_swegym}.

\end{document}